\documentclass[final,3p,times]{elsarticle}

\usepackage{amssymb}
\usepackage{amsmath}
\usepackage{geometry}
\usepackage{times}
\usepackage{multirow}
\usepackage{graphicx}
\usepackage{amsmath,amssymb}
\usepackage{booktabs}
\usepackage{caption}
\usepackage{subcaption}
\usepackage{float}
\usepackage[colorlinks=true, citecolor=blue, linkcolor=blue, urlcolor=magenta]{hyperref}

\usepackage{xcolor}
\usepackage{longtable}
\usepackage{array}
\usepackage{ragged2e}
\usepackage{pdflscape}
\usepackage{placeins}
\usepackage{stfloats}
\newcolumntype{L}[1]{>{\RaggedRight\arraybackslash}p{#1}}

\journal{Image and Vision Computing}

\begin{document}

\begin{frontmatter}



\title{ED-SegDINO: Multi-Class Vehicle Damage Segmentation Using DINOv3 and an Efficient Multi-Scale Decoder} 


\author{Maleke Zribi\fnref{label1} }
\ead{malekezribi@gmail.com}
\author{Fares Bougourzi\corref{cor1}\fnref{label1}}
\ead{fares.bougourzi@uphf.fr}
\author{Yassin El-Hillali\fnref{label1}}
\ead{yassin.elhillali@uphf.fr}
\author{Ladji Fofana\fnref{label2}}
\ead{ladji.fofana@lne.fr}
\author{Hichem Nouira\fnref{label2}}
\ead{Hichem.Nouira@lne.fr}
\author{Abdelmalik Taleb-Ahmed\fnref{label1}}
\ead{Abdelmalik.Taleb-Ahmed@uphf.fr}
\affiliation[label1]{organization={Université Polytechnique Hauts-de-France (UPHF), Institute of Electronics, Microelectronics and Nanotechnology (IEMN)},
addressline={Campus Mont Houy},
            city={Valenciennes},
            postcode={59313}, 
            state={Hauts-de-France},
            country={France}}

\affiliation[label2]{organization={LNE-CNAM (LCM), Laboratoire national de métrologie et d'essais (LNE)},
addressline={1, rue Gaston Boissier}, 
            city={Paris},
            postcode={75015}, 
            state={Paris},
            country={France}}  
\cortext[cor1]{Corresponding author}

\begin{abstract}
Accurate pixel-level segmentation of vehicle exterior damage is essential for automated inspection, insurance assessment, resale evaluation, and maintenance support. Despite substantial progress in vehicle-damage analysis, existing studies have predominantly focused on damage classification and detection, while relatively fewer studies have addressed multi-class pixel-level segmentation of diverse vehicle damage types. Moreover, vehicle damage exhibits substantial variations in appearance, scale, and geometry, while fine-grained structures such as scratches and cracks remain particularly challenging to delineate because of their visual similarity to other damage categories and surrounding vehicle surfaces. In this work, we propose ED-SegDINO, a novel multi-class encoder–decoder architecture that combines a DINOv3 ConvNeXt encoder with an efficient multi-scale decoder. The decoder progressively processes and refines encoder features through a Cross-Scale Skip Refinement Module (CSRM) and a Multi-Scale Context Aggregation Module (MCAM). Deformable convolution-based reconstruction layers are further employed to recover fine spatial details while incorporating high-level semantic information. Experiments on the CarDD benchmark demonstrate that the Tiny configuration of ED-SegDINO achieves 77.38\% Dice and 68.72\% IoU with 7.41 GMACs, while the larger Base configuration further improves performance to 78.06\% Dice and 69.76\% IoU. Compared with existing segmentation architectures, ED-SegDINO achieves substantial performance improvements over models with comparable computational complexity, demonstrating a favorable performance–computation trade-off. Ablation studies further validate the contributions of the proposed decoder components and demonstrate the benefits of DINOv3 foundation-model pretraining over random initialization and conventional ImageNet-supervised pretraining, with particularly notable improvements for challenging damage categories such as cracks, dents, and scratches.  

\end{abstract}


\end{frontmatter}



\section{Introduction}
\label{sec:intro}

Automated vehicle damage assessment has become increasingly relevant to insurance claim processing, vehicle rental and resale services, and maintenance inspection~\cite{kuchler2024,mallios2023}. Conventional assessment generally requires human experts to inspect damaged vehicles, identify the affected regions, and estimate the extent of the damage~\cite{ma2023system}. Such procedures can be time-consuming and may be affected by variations in inspection conditions and evaluator judgment. Consequently, computer vision has increasingly been investigated as a means of supporting more rapid and reproducible vehicle inspection workflows~\cite{ren2015,long2015,ronneberger2015}.

Vehicle damage analysis can be addressed at different levels of granularity, ranging from image-level classification and object detection to pixel-level segmentation. While classification can determine whether a vehicle is damaged and object detectors can approximately localize damaged regions using bounding boxes, semantic or instance segmentation provides a substantially finer representation by assigning labels at the pixel level. This capability is particularly important for vehicle damage assessment because repair-related information depends not only on the presence of damage but also on its spatial extent, geometry, and damage type.

Pixel-wise semantic segmentation is one of the most challenging tasks in computer vision. Earlier segmentation approaches have relied predominantly on convolutional encoder-decoder architectures, including FCN~\cite{long2015}, U-Net~\cite{ronneberger2015}, and damage-specific adaptations of Mask R-CNN~\cite{zhang2020}. More recently, Transformer-based architectures such as SegFormer~\cite{xie2021}, TransUNet~\cite{chen2021transunet}, and Swin-UNet~\cite{cao2022swinunet} have provided stronger mechanisms for combining local and global visual information for pixel-wise segmentation.

Despite these advances, accurate vehicle damage segmentation remains challenging. Real-world damage regions vary substantially in size, appearance, contrast, and shape, ranging from large dents or shattered surfaces to narrow scratches and thin cracks. Multiple damage regions may also occur within the same image under different illumination conditions, viewpoints, backgrounds, and vehicle appearances~\cite{cardd2023,moon2026}. Small and structurally irregular damage categories, particularly scratches and cracks, remain difficult for conventional detection and segmentation approaches~\cite{cardd2023}. Recent work has further confirmed that boundary ambiguity and scale variation remain major limitations even when modern encoder-decoder architectures are employed~\cite{moon2026}. These challenges are further amplified by class imbalance and the high cost of obtaining accurate pixel-level annotations for specialized damage categories.

Due to the limited availability of pixel-level annotated data, training effective vehicle damage segmentation models remains challenging, as obtaining sufficient high-quality annotations is both time- and effort-intensive ~\cite{cardd2023, moon2026}. To address this issue, most existing approaches on semantic segmentation tasks rely on encoders pretrained on large-scale datasets such as ImageNet \cite{bougourzi2023pdatt, chen2021transunet, cao2022swinunet}. More recently, the emergence of foundation models has demonstrated their potential to provide strong pretrained representations for a wide range of downstream tasks, including semantic segmentation 
\cite{oquab2023dinov2,bougourzi2026recent, li2026dinounet}. However, transferring a foundation-model encoder to semantic segmentation is not sufficient by itself. Dense prediction requires the recovery of precise spatial information, the integration of features across multiple resolutions, and the reconstruction of accurate object boundaries. Consequently, the decoder plays a critical role in transforming generic pretrained representations into task-specific pixel predictions.

In this work, we investigate the transferability of foundation-model representations to semantic vehicle damage segmentation. We propose an encoder-decoder architecture, referred to as \textbf{ED-SegDINO} (Efficient Decoder-Segmentation DINO), which combines a DINOv3-pretrained \cite{simeoni2025dinov3} encoder with an efficient decoder designed to preserve fine spatial structures while incorporating multi-scale semantic context. The hierarchical ConvNeXt encoder provides feature representations at progressively different spatial resolutions. Shallow features are refined before being propagated through skip connections, while the deepest representation is enriched using multi-scale contextual aggregation. During decoding, these representations are progressively fused to recover damage boundaries and distinguish among the six CarDD damage categories.

The main contributions of this work are summarized as follows:

\begin{itemize}
\item We propose \textbf{ED-SegDINO}, a semantic vehicle damage segmentation architecture that combines a DINOv3-pretrained foundation-model encoder with an efficient task-specific decoder.

\item We design an efficient decoder that reconstructs pixel-level damage masks by exploiting multi-scale features extracted from the encoder at two feature levels.

\item We introduce a Cross-Scale Skip
Refinement Module to refine the features propagated through the skip connections and a multi-scale context aggregation module at the encoder bottleneck to enhance contextual representations.

\item We systematically investigate different pretraining mechanisms to assess the effectiveness of DINOv3-pretrained weights and identify an effective training strategy for vehicle damage segmentation on the CarDD dataset.

\item Extensive comparisons with state-of-the-art segmentation architectures demonstrate the effectiveness of the proposed approach, with particularly strong performance on challenging damage categories.

\end{itemize}


The remainder of this paper is organized as follows. Section \ref{sec:related_work} reviews the related work and positions our approach within the existing literature. Section \ref{sec:app} presents the proposed approach. Sections \ref{sec:experiments} and \ref{sec:limitations} present the experimental results and discuss the remaining challenges, respectively. Finally, Section \ref{sec:conclusion} concludes the paper.

\section{Related Work}
\label{sec:related_work}

Research on automated vehicle damage assessment has evolved from image-level classification to bounding-box localization and pixel-level damage segmentation. This section focuses on the literature most directly related to the present work. We first review vehicle damage classification, localization, segmentation, and severity-estimation approaches. We then discuss semantic segmentation architectures and position our approach within the existing literature.

\subsection{Vehicle Damage Classification}

Vehicle damage classification has attracted increasing attention as an important component of automated vehicle inspection and insurance assessment systems. Early deep learning approaches primarily investigated convolutional neural networks (CNNs) and transfer learning for recognizing different types of vehicle damage. Patil et al.~\cite{patil2017} addressed fine-grained car damage classification and compared several learning strategies, including training CNNs from scratch, domain-specific pre-training, transfer learning, and ensembling of trained models. Their results demonstrated that transfer learning and model ensembles are particularly effective to cope with the scenarios when limited labeled training data are available.

Building upon transfer learning strategies, Tian and Han~\cite{tian2022} investigated pre-trained deep CNNs for automobile damage image classification. Their framework employed deep networks for feature extraction from original and augmented images, followed by conventional classifiers, including logistic regression and support vector machines. This study demonstrated the potential of combining transferable deep representations with conventional machine learning classifiers for automated insurance-oriented damage assessment.

Other studies have focused on comparing different pre-trained CNN architectures for multi-class vehicle damage recognition. For example, Dwivedi et al.~\cite{dwivedi2019deep} investigated multiple pre-trained CNN models and employed differential learning rates for different network components, demonstrating the effectiveness of transfer learning for multi-class damage recognition. Similarly, Sruthy et al.~\cite{sruthy2021car} evaluated several CNN models, including  Inception-v3 \cite{Szegedy_2016_CVPR}, Xception
\cite{Chollet_2017_CVPR}, VGG16 and VGG19 \cite{Simonyan15} ResNet50
\cite{He_2016_CVPR}, and MobileNet \cite{Howard2017MobileNets}, highlighting the potential of lightweight architectures for vehicle damage classification.

More recently, Lee et al.~\cite{lee2024} introduced the Three-Quarter View Car Damage Dataset (TQVCD) and evaluated several modern deep learning architectures, including ResNet-50 \cite{He_2016_CVPR}, DenseNet-161 \cite{Huang_2017_CVPR}, EfficientNet-B0 \cite{Tan2019EfficientNet}, MobileNet-V2 \cite{Sandler_2018_CVPR}, 
and Vision Transformer (ViT) \cite{Dosovitskiy2021ViT}. Their approach formulated vehicle damage recognition using multiple binary classifiers and further improved robustness through ensembling models and the combination of predictions obtained from RGB and grayscale images.

Overall, existing classification-based approaches have evolved from conventional CNN training toward transfer learning, lightweight CNN architectures, ensemble learning, and transformer-based models. Nevertheless, vehicle damage classification remains challenging because of limited public datasets, substantial variations in vehicle appearance and viewpoints, illumination changes, and the high visual similarity between certain damage categories~\cite{patil2017,lee2024}. While these methods focus on assigning damage labels at the image level, subsequent research has extended deep learning techniques toward damage localization through object detection and pixel-level damage delineation through semantic and instance segmentation.

\subsection{Vehicle Damage Detection}

Vehicle damage detection focuses on identifying and localizing damaged regions, typically using bounding boxes, and constitutes an intermediate step between image-level damage classification and pixel-level segmentation. Early approaches primarily relied on conventional convolutional detection architectures and transfer learning. Qaddour and Siddiqa~\cite{qaddour2023} investigated Mask R-CNN-based vehicle damage localization and severity assessment using transfer learning. Several pretrained CNN backbones were evaluated within an automated damage-estimation framework, demonstrating the effectiveness of transferred visual representations for identifying damaged regions and estimating their severity. However, the approach remains based on supervised CNN representations and a relatively conventional detection architecture.

Mallios et al.~\cite{mallios2023} investigated vehicle damage detection and severity estimation in an insurance-oriented setting using images acquired under in-the-wild conditions. Their work highlights the practical challenges associated with damage localization in unconstrained photographs, where variations in illumination, viewpoint, background, and image quality can substantially affect detection performance. Nevertheless, the use of proprietary insurance data limits direct reproducibility and comparison with methods evaluated on publicly available benchmarks.

Ma et al.~\cite{ma2025} proposed an end-to-end vehicle damage assessment system that processes multiple post-accident photographs and combines vehicle-part localization with damage localization. The framework identifies relevant vehicle parts and damaged regions before aggregating information across multiple views to generate a comprehensive damage assessment. This work demonstrates the importance of combining part-level and damage-level localization for practical assessment scenarios. However, its application-specific datasets and multi-stage design make direct comparison with single-image public damage-detection benchmarks difficult.

More recently, Hasan et al.~\cite{hasan2024groundingcardd} introduced GroundingCarDD, a text-guided multimodal framework for vehicle-damage localization based on phrase grounding. By incorporating textual descriptions together with visual information, the method aims to distinguish actual damage from visually similar patterns such as reflections, shadows, and other vehicle features. Although this approach provides a more contextual form of damage localization, its primary objective is multimodal phrase grounding rather than conventional closed-set bounding-box detection.

Overall, existing vehicle damage detection approaches have progressed from CNN- and transfer-learning-based localization toward multi-view assessment and multimodal, text-guided localization. However, many existing methods rely on private or application-specific datasets, conventional supervised backbones, or specialized multi-stage pipelines. These limitations motivate the investigation of more general and efficient visual representations for robust damage localization under diverse vehicle appearances and imaging conditions.

\subsection{Vehicle Damage Segmentation}

Vehicle damage segmentation aims to delineate damaged regions at the pixel level and can be formulated as binary damage segmentation, instance segmentation, or multi-class semantic segmentation. Compared with image-level classification and bounding-box-based detection, segmentation provides detailed information about the spatial extent and boundaries of damage, which is particularly important for automated insurance assessment, repair planning, and severity estimation. However, existing vehicle-damage segmentation studies have predominantly focused on binary damaged-region segmentation or instance-level mask prediction, while dense multi-class semantic segmentation of different damage types remains comparatively underexplored.

Early work primarily investigated instance-segmentation architectures derived from region-based object detectors. Zhang et al.~\cite{zhang2020} proposed an improved Mask R-CNN framework for vehicle-damage segmentation. Their approach combined a ResNet backbone with a Feature Pyramid Network (FPN), refined region-proposal parameters, RoIAlign, and scale-dependent loss weighting to improve the segmentation of damages with different sizes. The method demonstrated the feasibility of pixel-level damage localization and improved segmentation performance over the original Mask R-CNN. Nevertheless, it relied on a relatively small self-collected dataset and retained the computational complexity of a two-stage instance-segmentation pipeline, which may limit its efficiency and generalization to more diverse real-world scenarios.

Similarly, Qaddour and Siddiqa~\cite{qaddour2023} employed Mask R-CNN with several transfer-learned CNN backbones, including Inception-ResNetV2, VGG-16, and VGG-19, for vehicle damage instance segmentation, localization, classification, and severity assessment. Their results demonstrated the benefits of transfer learning for learning damage representations from limited training data. However, their approach remained dependent on conventional CNN-based representations and region-based instance segmentation, without investigating more recent Transformer-based architectures or evaluating performance on larger and more diverse public benchmarks.

The introduction of the CarDD dataset~\cite{cardd2023} provided an important public benchmark for vision-based vehicle damage analysis. CarDD contains 4,000 high-resolution images and more than 9,000 annotated damage instances belonging to six categories, including dents, scratches, cracks, glass shatter, lamp breakage, and tire flatness. The availability of pixel-level annotations has facilitated research on damage detection and instance segmentation and allows the reproducibility and comparability of vehicle-damage analysis methods.

Panboonyuen et al.~\cite{panboonyuen2023mars} proposed MARS, a mask-refinement framework specifically designed for car damage instance segmentation. The method employs self-attention with sequential quadtree nodes to capture global dependencies and refine coarse instance masks, particularly around irregular and complex damage boundaries. MARS demonstrated improvements over conventional instance-segmentation approaches, including Mask R-CNN, PointRend, and Mask Transfiner. However, its formulation remains instance based, requiring the separation of individual damage occurrences rather than directly learning a unified dense semantic representation of all damage categories.

More recently, Moon et al.~\cite{moon2026} proposed an encoder--decoder network for \emph{binary} vehicle damage segmentation. Their method was designed to address multiple damaged regions with different spatial scales and irregular boundaries through multi-resolution feature extraction, multi-scale feature aggregation, and attention-guided boundary refinement. The work highlights the importance of capturing fine and jagged damage structures, particularly when several damaged regions appear simultaneously in an image. However, all damaged regions are treated as a common foreground class, and the method therefore does not address multi-class semantic segmentation of different damage types.

Overall, existing research has demonstrated substantial progress in vehicle damage segmentation, particularly through binary damaged-versus-background segmentation and instance-level mask prediction. Nevertheless, \emph{dense multi-class semantic segmentation of vehicle damage remains comparatively limited}. Most existing methods either assign all damaged pixels to a single foreground category or generate separate masks for detected damage instances using region-based architectures. Consequently, they do not directly address the problem of assigning every damaged pixel to a specific damage category within a unified semantic segmentation framework.

This limitation is particularly important for datasets such as CarDD, where damage categories exhibit substantial differences in visual appearance, scale, and geometry. Fine structures such as scratches and cracks may occupy only a small portion of the image and can easily be confused with reflections, shadows, textures, or vehicle boundaries, whereas dents and shattered components often exhibit larger and more irregular spatial patterns. In addition, severe class imbalance and substantial variations in illumination, viewpoints, vehicle appearance, and background conditions further complicate dense multi-class damage segmentation. These challenges motivate the development of efficient semantic segmentation architectures capable of jointly recognizing and accurately delineating multiple vehicle damage categories at the pixel level.


\subsection{Semantic Segmentation Architectures}
\label{subsec}

Semantic segmentation architectures have evolved considerably from early convolutional models toward increasingly sophisticated encoder--decoder and attention-based frameworks. A major milestone was the introduction of Fully Convolutional Networks (FCNs) by Long et al.~\cite{long2015}, which replaced the fully connected layers of conventional classification networks with convolutional operations to enable end-to-end pixel-wise prediction. Subsequently, U-Net~\cite{ronneberger2015} introduced an encoder--decoder architecture with skip connections, enabling high-resolution spatial information from early encoder stages to be combined with deeper semantic representations. This design established the encoder--decoder paradigm as one of the fundamental principles of modern semantic segmentation.

Later CNN-based architectures focused on improving the representation of objects appearing at different scales and incorporating broader contextual information. PSPNet~\cite{zhao2017} introduced pyramid pooling to aggregate contextual information across multiple spatial resolutions, whereas DeepLabV3+~\cite{chen2018} combined atrous convolutions with an encoder--decoder structure to enlarge the receptive field while preserving spatial resolution and improving boundary delineation. These developments demonstrated the importance of combining high-level semantic representations with multi-scale and high-resolution spatial information.

The introduction of the Vision Transformer (ViT)~\cite{dosovitskiy2021} subsequently provided an alternative to convolutional feature extraction by modeling relationships between image patches through self-attention. Transformer-based segmentation architectures extended this principle to dense prediction. SegFormer~\cite{xie2021}, for example, employs a hierarchical Transformer encoder to generate multi-scale representations that are processed by a lightweight decoder. More general frameworks such as Mask2Former~\cite{cheng2022} demonstrated that masked attention and query-based representations can unify semantic, instance, and panoptic segmentation within a common architecture. Similarly, Mask DINO~\cite{li2022maskdino} extended the DINO detection framework to support unified object detection and segmentation through query-based mask prediction.

More recently, large-scale self-supervised visual models have opened another direction for semantic segmentation by providing powerful pre-trained representations that can be transferred to downstream dense-prediction tasks. DINOv2~\cite{oquab2023dinov2}, for example, produces general-purpose visual representations that can be exploited using relatively simple task-specific segmentation heads, while more specialized architectures such as Dino U-Net~\cite{li2026dinounet} combine frozen DINO-family features with dedicated decoder and adaptation modules. These developments suggest that large-scale pre-trained encoders can provide strong semantic representations for segmentation while reducing the need to learn visual features entirely from task-specific datasets.

However, existing segmentation architectures and recent foundation-model-based approaches differ substantially in how they exploit encoder and decoder representations. In many foundation-model-based segmentation studies, research attention is primarily directed toward selecting or adapting increasingly powerful pre-trained encoders, whereas the decoder is often treated as a secondary component or evaluated only through a limited set of architectural choices. Consequently, the interaction between the quality of foundation-model representations and the design of an efficient decoder remains insufficiently explored. Moreover, existing comparisons are frequently restricted to a specific application domain or dataset and typically consider only a limited number of training and initialization scenarios, such as frozen pre-trained encoders or a single fine-tuning configuration. This makes it difficult to determine whether observed performance improvements originate primarily from the encoder itself, the decoder design, the initialization strategy, or their interaction.

Motivated by these limitations, the proposed approach positions itself within the recent progression of semantic segmentation architectures while explicitly investigating the complementary roles of the encoder and decoder. Rather than focusing exclusively on the use of an increasingly powerful foundation-model backbone, our work exploits a DINO-family foundation model as a strong visual encoder and investigates how its representations can be effectively transformed into accurate dense predictions through an efficient decoder. The experimental comparison in Section~\ref{sec:experiments} further evaluates this design in relation to alternative segmentation architectures and initialization strategies, allowing the contribution of the encoder and decoder choices to be assessed more systematically. In this context, the proposed architecture aims to combine the strong transferable representations of foundation models with an efficient decoder specifically designed to preserve and progressively refine the spatial information required for multi-class vehicle damage segmentation.

\section{Proposed Approach}
\label{sec:app}

\begin{figure*}[t]
\centering
\includegraphics[width=\linewidth]{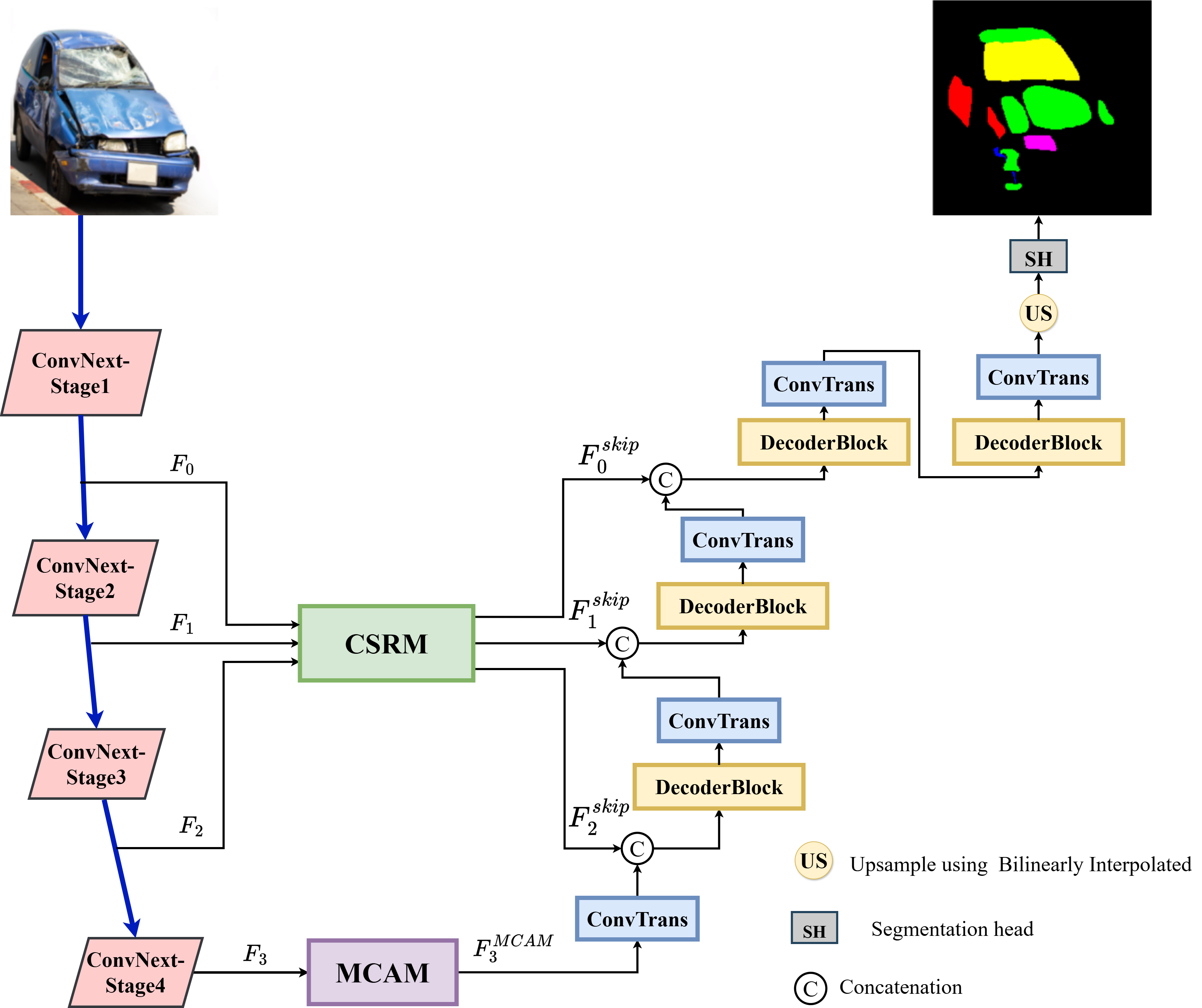}
\caption{Overview of our proposed Car-Damage segmentation approach ED-SegDINO.}
\label{fig:pipeline}
\end{figure*}

As summarized in Fig.~\ref{fig:pipeline}, our proposed ED-SegDINO approach consists of three main components: a foundation model encoder, feature enhancement models at the bottleneck and skip connection features and deformable-based decoder. In more details, DINO-v3 ConvNext is used as the encoder for our proposed approach which provides hierarchical muti-scale encoding features from the input image. The three first features are then processed through our proposed Cross-scale Skip Refinement Module
(CSRM) and the bottleneck features are further refined through our proposed Multi-scale Context Aggregation Module (MCAM). Finally, the decoder progressively reconstructs the segmentation map using the refined bottleneck features and the cross-scale skip refined features, through deformable based convolutional blocks. In the following, we detail each of component of the proposed approach.

\subsection{Encoder: DINO-Pretrained ConvNeXt}
In our proposed approach, we use ConvNeXt backbone, pretrained with the DINO self-supervised framework, as the encoder. ConvNeXt's hierarchical convolutional design naturally produces feature maps at four progressively coarser resolutions, one per stage, which we denote $F_0$, $F_1$, $F_2$, $F_3$. Compared to a Vision Transformer backbone, this hierarchical structure directly yields multi-scale features without requiring intermediate-layer extraction, while still benefiting from the strong, generic visual representations learned through DINO self-supervised pretraining. These multi-scale extracted features allow our proposed approach to preserve the fine-grained spatial features during the reconstruction phase, which is essential for accurately delineating both large and small damage regions.


\subsection{Cross-scale Skip Refinement Module}

The encoder produces feature representations at different spatial scales, each capturing complementary levels of spatial and semantic information. However, these features may contain redundant background responses and scale-specific noise that can be propagated through the skip connections to the decoder.
To enhance the information exchange among hierarchical encoder features before they are passed to the decoder, we introduce a \textbf{Cross-scale Skip Refinement Module (CSRM)}. The CSRM operates on the first three encoder features $F_0$, $F_1$, and $F_2$, which have spatial resolutions of $56\times56$, $28\times28$, and $14\times14$, respectively. Rather than directly fusing these features into a single representation, the CSRM first aligns them to a common spatial resolution, performs cross-scale feature interaction, and subsequently separates and restores them to their original scales. The resulting refined features are then used as scale-specific skip connections in the decoder.

Given the hierarchical encoder features,
$F_0 \in \mathbb{R}^{96\times56\times56}$, $F_1 \in \mathbb{R}^{192\times28\times28}$ and $F_2 \in \mathbb{R}^{384\times14\times14}$. The first step of the CSRM is spatial alignment. Specifically, $F_0$ is downsampled using a patch-merging operation, while $F_2$ is upsampled using a patch-expanding operation. The intermediate feature $F_1$ is retained at its original resolution. The aligned features are therefore defined as

\begin{equation}
\tilde{F}0 = \mathcal{P}{m}(F_0), \qquad
\tilde{F}_1 = F_1, \qquad
\tilde{F}2 = \mathcal{P}{e}(F_2).
\end{equation}

After spatial alignment, all three features have a spatial resolution of $28\times28$, with channel dimensions of 384, 192, and 96, respectively. They are concatenated along the channel dimension to construct a joint cross-scale representation:

\begin{equation}
F_{\mathrm{cat}} =
\operatorname{Concat}
\left(
\tilde{F}_0,\tilde{F}_1,\tilde{F}_2
\right).
\end{equation}

The resulting representation has the dimension

\begin{equation}
F_{\mathrm{cat}} \in
\mathbb{R}^{672\times28\times28}.
\end{equation}

The concatenated representation is first processed by a depthwise-separable convolution to facilitate local feature interaction while maintaining computational efficiency:

\begin{equation}
F_{\mathrm{dw}} = \mathcal{D}(F_{\mathrm{cat}}),
\end{equation}

where $\mathcal{D}(\cdot)$ denotes a depthwise-separable convolution consisting of a depthwise $3\times3$ convolution followed by a $1\times1$ pointwise convolution.

To adaptively emphasize informative feature channels and spatial locations, the resulting representation is subsequently processed by a residual Convolutional Block Attention Module (CBAM). First, channel attention is computed from the global average-pooled and global max-pooled representations:

\begin{equation}
M_c(F_{\mathrm{dw}}) =
\sigma\left(
\operatorname{MLP}
\left(
\operatorname{AvgPool}(F_{\mathrm{dw}})
\right)
+
\operatorname{MLP}
\left(
\operatorname{MaxPool}(F_{\mathrm{dw}})
\right)
\right).
\end{equation}

The channel-refined feature is then obtained as

\begin{equation}
F_c =
M_c(F_{\mathrm{dw}})
\odot
F_{\mathrm{dw}},
\end{equation}

where $\odot$ denotes element-wise multiplication.

Next, spatial attention is generated by aggregating channel-wise average and maximum responses and applying a $7\times7$ convolution:

\begin{equation}
M_s(F_c) =
\sigma\left(
f^{7\times7}
\left[
\operatorname{AvgPool}{c}(F_c);
\operatorname{MaxPool}{c}(F_c)
\right]
\right),
\end{equation}

where $[\cdot,;\cdot]$ denotes concatenation along the channel dimension, and $\operatorname{AvgPool}{c}$ and $\operatorname{MaxPool}{c}$ denote channel-wise average and maximum pooling, respectively. The spatially refined feature is expressed as

\begin{equation}
F_s =
M_s(F_c)
\odot
F_c.
\end{equation}

In the proposed implementation, the attention-refined representation is combined with the input to the CBAM block through a residual connection:

\begin{equation}
F_{\mathrm{CBAM}} =
F_s + F_{\mathrm{dw}}.
\end{equation}

This residual formulation preserves the original cross-scale representation while allowing the attention mechanism to selectively enhance informative channel and spatial responses.

Following attention refinement, a second depthwise-separable convolution is applied to further process the cross-scale representation:

\begin{equation}
F_{\mathrm{ref}} =
\mathcal{D}(F_{\mathrm{CBAM}}).
\end{equation}

The refined representation retains the joint channel dimension of 672 and is subsequently divided into three channel groups corresponding to the original encoder scales:
\begin{equation}
\operatorname{Concat}
\left(
\hat{F}_0,\hat{F}_1,\hat{F}_2
\right).
\end{equation}

The three feature groups are obtained by channel-wise splitting. Finally, the three channel groups are restored to their corresponding spatial resolutions. The first group is expanded from $28\times28$ to $56\times56$, the second group remains at $28\times28$, and the third group is merged from $28\times28$ to $14\times14$:

\begin{equation}
F_0^{\mathrm{skip}} =
\mathcal{P}_{e}(\hat{F}_0),
\qquad
F_1^{\mathrm{skip}} =
\hat{F}1,
\qquad
F_2^{\mathrm{skip}} =
\mathcal{P}{m}(\hat{F}_2).
\end{equation}

Consequently, the three refined skip features have the following dimensions: $F_0^{\mathrm{skip}}
\in
\mathbb{R}^{96\times56\times56}$,
$F_1^{\mathrm{skip}}
\in
\mathbb{R}^{192\times28\times28}$ and $
F_2^{\mathrm{skip}}
\in
\mathbb{R}^{384\times14\times14}$.

Thus, the CSRM enables information exchange across the three encoder scales while preserving their scale-specific feature representations. The concatenation within the module serves only as an intermediate representation for cross-scale interaction; the final output remains a set of three separate refined skip features. These refined features are subsequently provided to the decoder at their respective spatial resolutions, allowing the decoder to exploit both the hierarchical encoder information and the cross-scale contextual information learned by the CSRM.


\begin{figure*}[t]
    \centering
    \includegraphics[width=\linewidth]{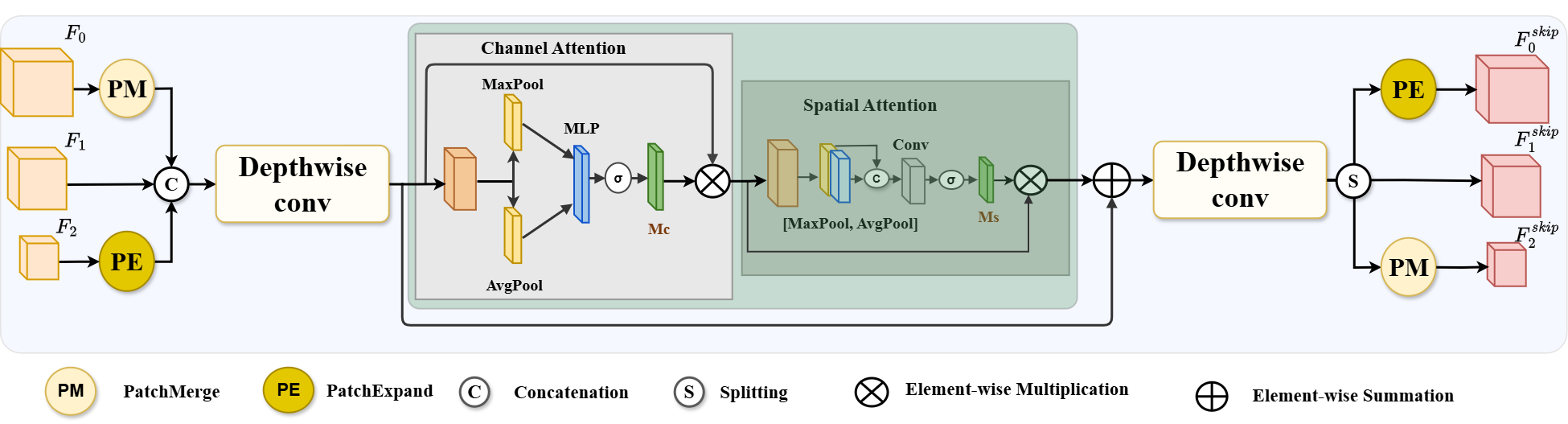}
    \caption{Overview of our proposed Cross-scale Skip Refinement Module (CSRM).}
    \label{fig:cbam}
\end{figure*}


\subsection{Multi-scale Context Aggregation Module}

\begin{figure*}[t]
    \centering
    \includegraphics[width=0.9\linewidth]{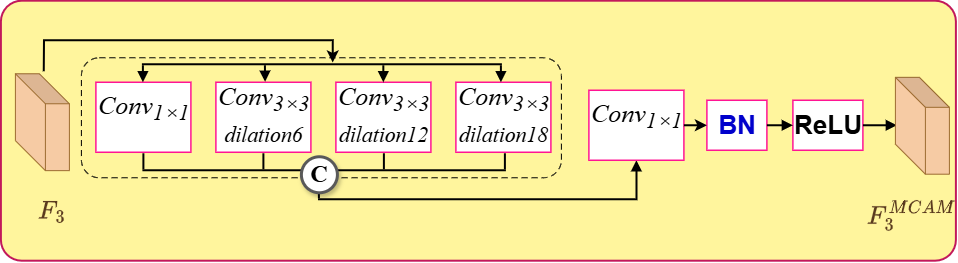}
    \caption{Internal structure of the Multi-scale Context Aggregation Module (MCAM).}
    \label{fig:mcam}
\end{figure*}

The deepest encoder feature $F_3$ provides the most semantically rich representation of the input image, but its low spatial resolution limits the direct modeling of spatially distributed damage patterns. To enhance the contextual representation at the bottleneck, we introduce a \textbf{Multi-scale Context Aggregation Module (MCAM)}, as illustrated in Fig.~\ref{fig:mcam}. The MCAM aggregates contextual information using parallel convolutional branches with different receptive fields, enabling the network to capture damage patterns with varying spatial extents while maintaining the spatial resolution of the bottleneck feature.

Let $F_3$ denote the deepest encoder feature. The MCAM consists of four parallel convolutional branches. The first branch employs a standard $1\times1$ convolution to transform the input feature while preserving its spatial resolution:

\begin{equation}
F_{1\times1}
=
\operatorname{Conv}_{1\times1}(F_3).
\end{equation}

The remaining three branches employ $3\times3$ atrous convolutions with dilation rates of 6, 12, and 18, respectively. These branches provide different effective receptive fields while preserving the spatial resolution:

\begin{equation}
F_r
=
\operatorname{Conv}_{3\times3}^{r}(F_3),
\qquad
r\in\{6,12,18\}.
\end{equation}

where $r$ denotes the dilation rate. The outputs of the four parallel branches are then concatenated:

\begin{equation}
F_{\mathrm{agg}}
=
\left[F_{1\times1}
,
F_6
,
F_{12}
,
F_{18}\right].
\end{equation}

The aggregated representation is processed by 1 by 1 convolutional block that projects the number of channel to $F_3$, followed by normalized using Batch Normalization and activated by a ReLU function:

\begin{equation}
F_3^{\mathrm{MCAM}}
=
\operatorname{ReLU}
\left(
\operatorname{BN}
\left( \operatorname{Conv}_{1\times1}
\left(F_{\mathrm{agg}}\right)
\right)
\right).
\end{equation}

Through this parallel multi-scale processing, the MCAM combines local information from the standard convolution with contextual information obtained from atrous convolutions operating at different dilation rates. The resulting representation therefore provides enriched contextual cues for the subsequent decoder, facilitating the characterization of vehicle damage with different spatial extents while preserving the bottleneck feature resolution.

\subsection{Deformable-Convolutional Decoder}

The decoder progressively reconstructs the segmentation representation from the refined bottleneck feature while integrating the multi-scale features generated by the CSRM. As illustrated in Fig.~\ref{fig:pipeline}, the decoder consists of four decoding stages followed by a segmentation head. Each decoding stage contains an upsampling operation and a \textit{DecoderBlock}, while the first three stages additionally incorporate a skip connection from the encoder.

Let $F_3^{\mathrm{MCAM}}$ denote the refined bottleneck feature and let
$F_0^{\mathrm{skip}}$, $F_1^{\mathrm{skip}}$, and $F_2^{\mathrm{skip}}$
denote the three refined encoder features provided by the CSRM. Firstly, the refined bottleneck features $F_3^{\mathrm{MCAM}}$ are upsampled using transpose convolutional block ($\mathrm{ConvT}$):

\begin{equation}
D_3^{'} = \mathrm{ConvT}
\left(F_3^{\mathrm{MCAM}}\right).
\end{equation}

The upsampled feature is then concatenated with the corresponding skip feature and processed by the \textit{DecoderBlock} and transpose convolutional block, respectively:

\begin{equation}
D_3 =
 \mathrm{ConvT}_3 \left( \mathrm{DecoderBlock}_3
\left(
\left[
D_3^{'},
F_2^{\mathrm{skip}}
\right]
\right) \right).
\end{equation}

\begin{figure*}[t]
    \centering
    \includegraphics[width=0.8\linewidth]{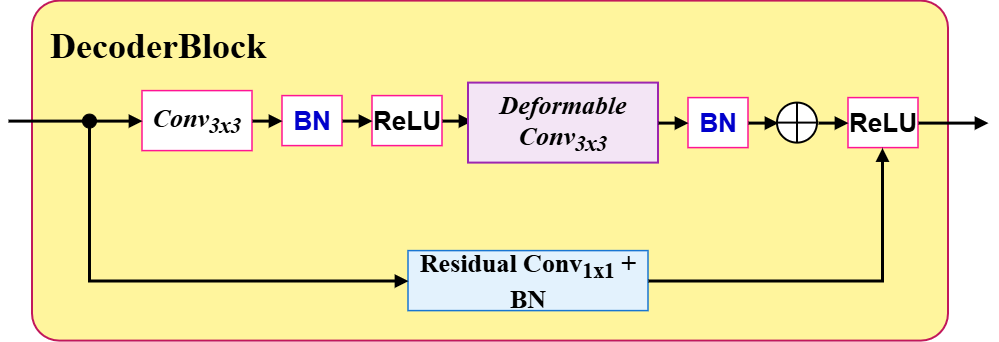}
    \caption{Architecture of the proposed decoder block.}
    \label{fig:decoder}
\end{figure*}

The \textit{DecoderBlock} is implemented as a residual deformable-convolutional block as shown in Fig. \ref{fig:decoder}. It first applies a standard $3\times3$ convolution followed by batch normalization and ReLU activation, and then refines the resulting features using a modulated deformable convolution. The deformable convolution learns spatial offsets and modulation masks from the intermediate features, allowing the block to adapt its sampling locations to local structures. A residual shortcut connects the block input to its output, with a $1\times1$ convolution used when the input and output channel dimensions differ. This design combines conventional feature extraction, spatially adaptive refinement, and residual learning within each decoding stage.

The same operation is repeated for the next two decoding stages. The second stage concatenates the features of first decoding stage and combines it with $F_1^{\mathrm{skip}}$:

\begin{equation}
D_2 =
 \mathrm{ConvT}_2 \left( \mathrm{DecoderBlock}_2
\left(
\left[
D_3,
F_1^{\mathrm{skip}}
\right]
\right) \right).
\end{equation}

Similarly, the third decoding stage is defined as:

\begin{equation}
D_1 =
 \mathrm{ConvT}_1 \left( \mathrm{DecoderBlock}_1
\left(
\left[
D_2,
F_0^{\mathrm{skip}}
\right]
\right) \right).
\end{equation}

The fourth and final decoding stage differs from the preceding stages because no corresponding skip feature is available at this resolution. It therefore, the last \textit{DecoderBlock} and transpose convolutional blocks are directly processes $D_1$:

\begin{equation}
D_0 =
 \mathrm{ConvT}_0 \left( \mathrm{DecoderBlock}_0
\left(
D_1
\right) \right).
\end{equation}

Finally, the output of the fourth decoding stage is bilinearly interpolated (BI) to the original input resolution and passed to the \textit{SegHead} to generate the final pixel-wise segmentation map:

\begin{equation}
\hat{Y} =
\mathrm{SegHead}
\left(
\operatorname{BI}(D_1)
\right).
\end{equation}

Overall, the decoder can therefore be summarized as four progressive decoding stages followed by a segmentation head. The first three stages perform transposed-convolution-based upsampling, concatenation with the corresponding refined encoder feature, and deformable feature refinement through the \textit{DecoderBlock}. The fourth stage performs upsampling and deformable feature refinement without a skip connection, after which the \textit{SegHead} produces the final pixel-wise segmentation prediction.

\subsection{Test-Time Augmentation}
At inference time, Test-Time Augmentation (TTA) is employed to improve the robustness of the segmentation predictions. For each test image, the model is evaluated using three image scales ($0.75\times$, $1.0\times$, and $1.25\times$) and two horizontal-flip configurations (original and horizontally flipped), resulting in six augmented predictions per image. For each augmentation, the predicted logits are converted into class probabilities using a softmax operation. Predictions from all augmented versions are then spatially aligned to the original image resolution and averaged to obtain the final probability map. This averaged prediction is subsequently used to compute the  evaluation metrics.

\section{Experiments and Results}
\label{sec:experiments}

\subsection{Experimental Setup}
\label{expset}

The proposed ED-SegDINO approach and the comparison semantic segmentation architectures are implemented using PyTorch and trained on a machine equipped with two NVIDIA RTX 6000 GPUs. The AdamW optimizer is employed for all models. For the architectures exploiting DINO foundation model as encoder, two initial learning rates are used: $10^{-5}$ for the DINO-based foundation backbone and $10^{-4}$ for the remaining architectural components. For the comparison architectures that do not employ a DINO-based encoder, a single initial learning rate of $10^{-4}$ is used, which yielded better empirical performance. The weight decay is set to $10^{-4}$, with $\epsilon=10^{-5}$ for numerical stability.

All models are trained for 300 epochs using a batch size of 16 and an input resolution of $224\times224$ pixels. The learning-rate schedule consists of a 10-epoch linear warm-up, during which the learning rate increases from $0.01$ to $1.0$ times the corresponding initial learning rate, followed by cosine annealing over the remaining 290 epochs. The learning rate is gradually decreased to a minimum value of $\eta_{\min}=10^{-6}$.

The following data augmentation techniques are used during training: random horizontal and vertical flips with a probability of 0.5 each. Random rotation is subsequently applied with a probability of 0.5, with the rotation angle uniformly sampled from $[-30^\circ,30^\circ]$. In addition, Color Jitter augmentation is applied with brightness and contrast factors of 0.3, a saturation factor of 0.2, and a hue factor of 0.05. Geometric transformations are applied identically to the images and their corresponding masks, whereas color augmentation is applied only to the input images. 

The training loss function combines a multi-class Cross-Entropy loss and a multi-class Dice loss with equal weighting:

\begin{equation}
\mathcal{L} = \lambda_{\mathrm{CE}} \times \mathcal{L}_{\mathrm{CE}}
+
\lambda_{\mathrm{Dice}} \times\mathcal{L}_{\mathrm{Dice}},
\end{equation}
where $\lambda_{\mathrm{CE}}=0.5$ and $\lambda_{\mathrm{Dice}}=0.5$. The CE loss promotes accurate pixel-wise classification, while the Dice loss encourages spatial overlap between the predicted and ground-truth segmentation regions.

To reduce the influence of stochastic training variability, each model is trained using five independent runs with different random seeds. All quantitative results are reported as the mean $\pm$ standard deviation across these five runs.

\subsection{Instance-to-Semantic Segmentation Comparison}
\label{subsec}

Car damage segmentation has received relatively limited attention compared with more established semantic segmentation tasks. The CarDD benchmark~\cite{cardd2023} provides a dataset for investigating vehicle damage localization and segmentation; however, its proposed DCN+ approach is formulated as an instance segmentation method. Since our work focuses on semantic segmentation, we investigate how an instance segmentation approach compares with DINO-based semantic segmentation models under a common pixel-level evaluation protocol.

For DCN+~\cite{cardd2023}, we convert the predicted instance masks and their associated class labels into semantic segmentation masks by assigning each pixel to the corresponding damage category. We then compute the semantic segmentation metrics used throughout this work, namely Dice, IoU, and HD95. For DCN+, we use the original training settings and implementation provided by the authors~\cite{cardd2023}. For the DINO-based semantic segmentation architectures, namely the lightweight DINOv2 segmentation head~\cite{dinov2seg2023} and DINO U-Net~\cite{li2026dinounet}, we use the same training protocol described in Section~\ref{expset}.

Table~\ref{tab:dino_comparison} compares the resulting segmentation quality and computational cost. The DINO-based semantic segmentation models obtain higher Dice and IoU scores and substantially lower HD95 than DCN+ under our semantic segmentation evaluation protocol. In particular, the lightweight DINOv2 segmentation head~\cite{dinov2seg2023} achieves a Dice score of $73.51\%$ and an IoU of $64.77\%$, compared with $66.21\%$ and $60.68\%$ for DCN+, respectively. It also produces a substantially lower HD95 of $21.46$ pixels compared with $54.21$ pixels for DCN+. These results indicate that DINO-based representations can provide effective features for semantic vehicle-damage segmentation, even with a relatively lightweight segmentation head.

Among the two DINO-based semantic segmentation configurations, the lightweight DINOv2 segmentation head~\cite{dinov2seg2023} achieves higher Dice ($73.51\%$ vs.\ $70.86\%$), IoU ($64.77\%$ vs.\ $61.93\%$), and lower HD95 ($21.46$ vs.\ $22.91$) than DINO U-Net~\cite{li2026dinounet}. In terms of computational complexity, DINOv2 with the lightweight segmentation head requires 5.77 GMACs and has 22.94M parameters, whereas DINO U-Net requires 25.06 GMACs and has 6.19M parameters. Thus, DINO U-Net uses fewer parameters but incurs approximately $4.3\times$ higher computational cost, while achieving lower segmentation performance across all three evaluated metrics. This observation motivates our investigation of more efficient decoder designs for DINO-based encoders in semantic segmentation.

\begin{table*}[t]
    \centering
    \caption{Comparison between a Instance Segmentation (DCN+) and Semantic Segmentation architectures (DINO-based) for car damage segmentation.}
    \label{tab:dino_comparison}
    \resizebox{\textwidth}{!}{%
    \begin{tabular}{lccccc}
        \toprule
        \textbf{Architecture}   & \textbf{Mean Dice (\%)} & \textbf{Mean IoU (\%)} & \textbf{Mean HD95 (px)}& \textbf{Params (M)} & \textbf{FLOPs (GMAC)} \\
        \midrule
        DCN+~\cite{cardd2023}$^{\dagger}$     & $66.21\pm0.39$ & $60.68\pm0.37$ & $54.21\pm1.64$ & 64.05 &268.11\\ \hline
        
        DINOv2 (seg.\ head, light)(2024) & \textbf{73.51 $\pm$ 0.70} & \textbf{64.77 $\pm$ 0.66} & \textbf{21.46 $\pm$ 0.30} & 22.94 &  \textbf{5.77} \\
        
        DINO U-Net~\cite{li2026dinounet}(2026)   & 70.86 $\pm$ 0.37 & 61.93 $\pm$ 0.24 & 22.91 $\pm$ 2.09& \textbf{6.19}& 25.06 \\
        \bottomrule
    \end{tabular}%
    }
\end{table*}

Despite requiring roughly $4.3\times$ fewer GMACs, the lightweight DINOv2 segmentation head slightly outperforms Dino U-Net on every quality metric (accuracy, Dice, IoU, and boundary error HD95) on our data, while using more parameters (22.94M vs.\ 6.19M). This suggests that, at least for our vehicle-damage segmentation setting, the additional adapter and projection machinery introduced by Dino U-Net does not translate into a clear accuracy gain over a simple, computationally cheaper probe on frozen DINOv2 features -- a finding that directly motivates the decoder design explored in the remainder of this work.

\subsection{Ablation Study}
\label{sec:ablation}

To evaluate the contribution of each architectural component, we progressively construct the proposed approach through a series of controlled ablation experiments. Starting from the DINO-pretrained backbone used as the encoder, we investigate the individual and combined contributions of the proposed Cross-scale Skip Refinement Module (CSRM), Multi-scale Context Aggregation Module (MCAM), and deformable-based decoder. For a fair comparison, all models are trained using the same optimization strategy and evaluated over five independent runs.

In addition to the architectural ablations, we investigate the effect of Test-Time Augmentation (TTA) and the encoder pretraining strategy. Table~\ref{tab:ablation_full} summarizes the ablation results, together with the computational complexity of each configuration in terms of the number of trainable parameters and FLOPs. The segmentation performance is reported using Dice score, IoU, and HD95, with results provided both with and without TTA. Table~\ref{tab:ablation_class} further reports the Dice score for each damage class across the different ablation configurations, providing a more detailed analysis of the contribution of each component to the segmentation of individual damage categories.


\subsubsection{Effect of Decoder Design}
In this ablation, we focus on the setting without Test-Time Augmentation (TTA) to isolate the contribution of the architectural components. Starting from the ConvNeXt U-Net baseline, which achieves a Mean Dice of $75.19\%$, a Mean IoU of $66.42\%$, and an HD95 of 21.62 pixels, incorporating CSRM improves the segmentation performance to $75.49\%$ Dice and $66.64\%$ IoU, while reducing HD95 to 21.19 pixels. This improvement is obtained with only a moderate increase in computational cost, from 6.53 to 7.00 GMACs. Adding MCAM to the baseline further improves the performance, achieving $76.09\%$ Dice, $67.35\%$ IoU, and 20.97-pixel HD95. These results indicate that multi-scale contextual information provides complementary information for vehicle-damage segmentation.

When both CSRM and MCAM are incorporated, the resulting model achieves $75.61\%$ Dice, $66.87\%$ IoU, and 20.65-pixel HD95. Although this configuration improves upon the baseline, its Dice and IoU remain slightly lower than those obtained by adding MCAM alone. This observation motivates the use of the proposed deformable-based decoder to further improve feature reconstruction and boundary localization. With the complete ED-SegDINO architecture, the Tiny variant achieves $76.27\%$ Dice, $67.55\%$ IoU, and 19.66-pixel HD95, while the Base variant achieves $77.46\%$ Dice, $69.01\%$ IoU, and 18.42-pixel HD95. The consistent improvement across Dice, IoU, and HD95 demonstrates the contribution of the proposed decoder to the overall segmentation performance.

Furthermore, scaling the DINO-based encoder from the Tiny to the Base variant consistently improves all three evaluation metrics. Dice increases from $76.27\%$ to $77.46\%$, Mean IoU from $67.55\%$ to $69.01\%$, and HD95 decreases from 19.66 to 18.42 pixels. This improvement is accompanied by an increase in computational complexity from 7.41 to 19.51 GMACs and in the number of parameters from 45.10M to 110.25M, corresponding to approximately $2.6\times$ more GMACs and $2.4\times$ more parameters. These results show that increasing the encoder capacity within the ED-SegDINO architecture leads to measurable improvements in vehicle-damage segmentation performance.

\begin{table*}[tp]
\centering
\caption{Ablation studies of the proposed components of our proposed ED-SegDINO presenting the computational complexity for each scenario and global metrics averaged over 5 runs — selected models (\% except HD95 in px)}
\label{tab:ablation_full}
\renewcommand{\arraystretch}{1.3}
\setlength{\tabcolsep}{5pt}
\footnotesize
\resizebox{\textwidth}{!}{%
\begin{tabular}{lcccccc}
\toprule
\textbf{Model}& \textbf{Params (M)} & \textbf{FLOPs (GMAC)}  & \textbf{TTA} & \textbf{Mean Dice (\%)} &
\textbf{Mean IoU (\%)} & \textbf{Mean HD95 (px)} \\
\midrule
\multirow{2}{*}{ConvNeXt UNet}& \multirow{2}{*}{31.92} & \multirow{2}{*}{6.53} 
 & w/o  & $75.19\pm0.95$ & $66.42\pm0.94$ & $21.62\pm0.97$ \\
 & & & w/  &  $75.87\pm0.79$ & $67.15\pm0.81$ & $20.31\pm0.45$ \\
 \midrule
\multirow{2}{*}{ConvNeXt UNet + CSRM} &  \multirow{2}{*}{33.06}&\multirow{2}{*}{7.00} 
 & w/o  & $75.49\pm0.59$ & $66.64\pm0.56$ & $21.19\pm0.85$ \\
 & & & w/   & $75.92\pm0.70$ & $67.20\pm0.61$ & $20.11\pm0.33$ \\
\midrule
\multirow{2}{*}{ConvNeXt UNet + MCAM}& \multirow{2}{*}{35.80} & \multirow{2}{*}{7.46} 
 & w/o &  $76.09\pm1.03$ & $67.35\pm0.87$ & $20.97\pm0.71$ \\
 & & & w/   & $76.79\pm1.04$ & $68.08\pm1.02$ & $19.82\pm0.63$ \\

\midrule
\multirow{2}{*}{ConvNeXt UNet + CSRM+ MCAM } & \multirow{2}{*}{44.73}& \multirow{2}{*}{7.58} 
 & w/o  & $75.61\pm0.99$ & $66.87\pm1.01$ & $20.65\pm0.55$ \\
 & & & w/   & $76.42\pm0.68$ & $67.74\pm0.67$ & $19.86\pm0.77$ \\
\midrule
\multirow{2}{*}{ED-SegDINO tiny (ours)}& \multirow{2}{*}{45.10} & \multirow{2}{*}{7.41} 
 & w/o  & $76.27\pm0.29$ & $67.55\pm0.29$ & $19.66\pm0.54$ \\
 & & & w/   & $77.38\pm0.71$ & $68.72\pm0.67$ & $18.95\pm0.55$ \\
\midrule
\multirow{2}{*}{\textbf{ED-SegDINO base (ours)}} & \multirow{2}{*}{110.25} &\multirow{2}{*}{19.51} 
 & w/o  & $77.46\pm1.32$ & $69.01\pm1.48$ & $18.42\pm1.00$ \\
 & & & w/
   & $\mathbf{78.06\pm1.61}$
   & $\mathbf{69.76\pm1.68}$
   & $\mathbf{18.26\pm0.79}$ \\
\bottomrule
\end{tabular}%
}
\end{table*}


\begin{table*}[tp]
\centering
\caption{Ablation studies of the proposed components of our  ED-SegDINO approach presenting per class Dice Score (\%).}
\label{tab:ablation_class}
\renewcommand{\arraystretch}{1.3}
\setlength{\tabcolsep}{4pt}
\footnotesize
\resizebox{\textwidth}{!}{%
\begin{tabular}{lcccccccccccc}
\toprule
\textbf{Class}
  & \textbf{CNXT w/o} & \textbf{CNXT w/}
  & \textbf{CNXT+MCAM}
  & \textbf{Prop. w/o} & \textbf{Prop. w/}
  & \textbf{Prop.+MCAM w/o} & \textbf{Prop.+MCAM w/}
  & \textbf{ED-S-t w/o} & \textbf{ED-S-t w/}
  & \textbf{ED-S-b w/o} & \textbf{ED-S-b w/} \\
\midrule
background
  & 96.27 & 96.42
  & 96.34
  & 96.27 & 96.47
  & 96.34 & 96.50
  & 96.43 & 96.60
  & 96.57 & \textbf{96.75} \\
dent
  & 77.38 & 78.14
  & 77.87
  & 76.84 & 78.08
  & 77.18 & 78.03
  & 77.24 & 78.31
  & 79.49 & \textbf{80.11} \\
scratch
  & 71.48 & 71.41
  & 72.29
  & 71.56 & 72.82
  & 72.47 & 72.97
  & 71.66 & 72.52
  & 74.22 & \textbf{75.19} \\
crack
  & 40.30 & 41.32
  & 42.07
  & 40.35 & 41.83
  & 42.13 & 43.99
  & 42.13 & 43.78
  & 44.81 & \textbf{45.09} \\
glass\_shatter
  & 91.26 & 92.33
  & 95.10
  & 93.95 & 92.26
  & 91.12 & 92.38
  & 96.00 & 95.33
  & \textbf{96.00}* & 94.11 \\
lamp\_broken
  & 75.72 & 76.72
  & 75.90
  & 75.78 & 76.52
  & 75.25 & 76.03
  & 76.58 & 78.90
  & 77.33 & \textbf{77.58} \\
tire\_flat
  & 79.70 & 80.83
  & 79.68
  & 81.27 & 79.43
  & 81.54 & 81.29
  & 80.81 & 84.45
  & 84.54 & \textbf{85.24} \\
\bottomrule
\end{tabular}%
}
\vspace{2pt}

{\footnotesize\textit{CNXT = ConvNeXt UNet; Prop. = adding the proposed CSRM; ED-S-t / ED-S-b = ED-SegDINO tiny / base.}}
\end{table*}

\subsubsection{Effect of Encoder Pretraining Strategy}
\label{sec:pretraining}
\begin{figure}[H]
\centering
\begin{subfigure}[b]{0.9\linewidth}
    \centering
    \includegraphics[width=\linewidth]{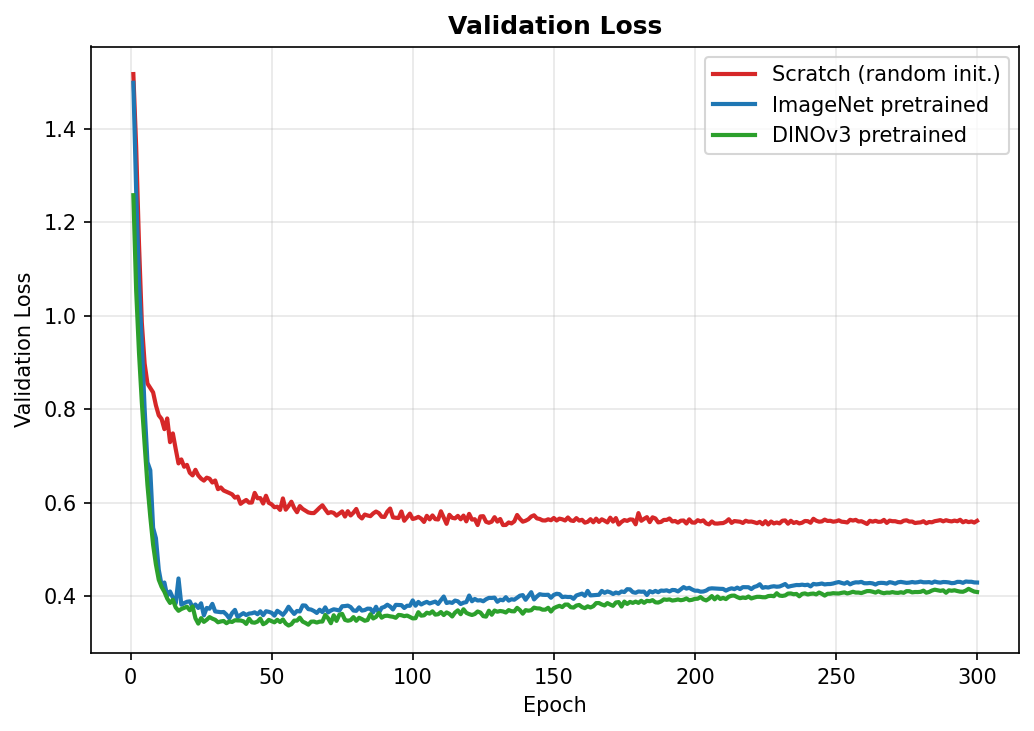}
    \caption{Validation loss}
\end{subfigure}
\vspace{0.5em}
\begin{subfigure}[b]{0.9\linewidth}
    \centering
    \includegraphics[width=\linewidth]{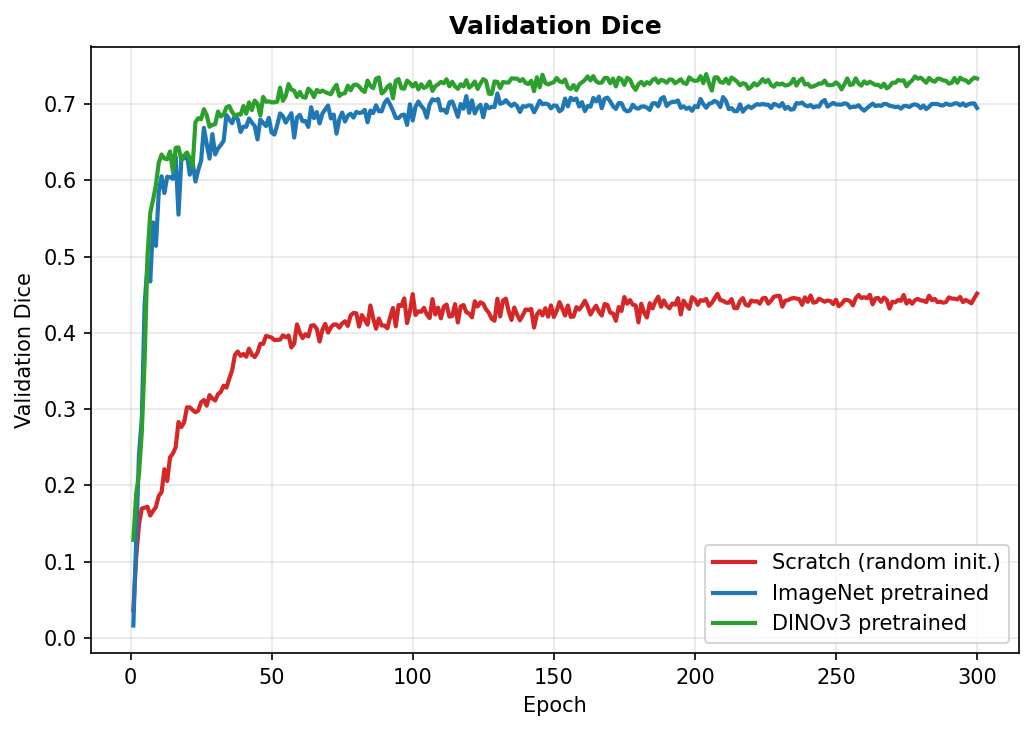}
    \caption{Validation Dice}
\end{subfigure}
\caption{Training convergence in terms of validation loss (a) and validation Dice score (b) across epochs for the three encoder initialization strategies: random initialization (scratch), ImageNet pretraining, and DINOv3 pretraining.}
\label{fig:pretraining_convergence}
\end{figure}

To isolate the contribution of the encoder's pretraining strategy, we compare three initialization schemes for our proposed ED-SegDINO-Tiny: random initialization (training from scratch), standard ImageNet supervised pretraining, and DINOv3 self-supervised pretraining \cite{simeoni2025dinov3}. Table~\ref{fig:pretraining_convergence} reports the corresponding global segmentation metrics, while Table~\ref{tab:pretraining_class} provides the per-class Dice scores.

As shown in Table~\ref{fig:pretraining_convergence}, training from scratch results in substantially lower segmentation performance, with a mean Dice of 49.63\%, mean IoU of 40.48\%, and mean HD95 of 44.95 pixels. This degradation indicates that the limited number of annotated damage samples is insufficient to learn robust visual representations from scratch. In contrast, initializing the encoder with ImageNet-pretrained weights substantially improves performance, increasing the mean Dice to 73.98\% and the mean IoU to 64.87\%, while reducing the mean HD95 to 22.03 pixels. This improvement highlights the benefit of transferring visual representations learned from large-scale natural-image classification.

Replacing ImageNet initialization with DINOv3 self-supervised pretraining yields a further improvement, achieving a mean Dice of 76.27\%, mean IoU of 67.55\%, and mean HD95 of 19.66 pixels without test-time augmentation (TTA). Compared with ImageNet pretraining, DINOv3 provides gains of 2.29 percentage points in Dice and 2.68 percentage points in IoU, while reducing the HD95 by 2.37 pixels. With TTA, the Dice and IoU further increase to 77.38\% and 68.72\%, respectively. These results suggest that DINOv3 pretraining provides more effective transferable representations for this task than conventional ImageNet supervised initialization. In particular, the lower HD95 indicates improved boundary localization, which is important for fine-grained delineation of localized vehicle damage.
 
Table~\ref{tab:pretraining_class} further demonstrates that the gains from encoder pretraining are not uniform across damage categories. DINOv3 pretraining consistently improves the Dice score across all classes compared with both training from scratch and ImageNet initialization, with the most pronounced gains observed for thin, irregular, or structurally complex damage patterns. In particular, the Dice score for \textit{crack} increases substantially from 5.72\% with random initialization to 29.24\% with ImageNet pretraining and 42.13\% with DINOv3. Similarly, \textit{scratch} improves from 38.32\% to 60.49\% and 71.66\%, while \textit{dent} increases from 48.08\% to 64.90\% and 77.24\%, respectively. These improvements are especially notable for \textit{crack} and \textit{scratch}, whose thin and irregular structures make accurate pixel-level delineation particularly challenging. DINOv3 also substantially improves the segmentation of \textit{glass\_shatter} and \textit{lamp\_broken}, reaching Dice scores of 96.00\% and 76.58\%, respectively. In contrast, the \textit{background} class exhibits a smaller relative improvement, increasing from 91.18\% with random initialization to 96.43\% with DINOv3, reflecting its more homogeneous visual appearance and comparatively easier segmentation. Overall, these class-level results indicate that the benefit of DINOv3 pretraining extends beyond the aggregate metrics and is particularly evident for fine-grained and irregular damage structures, where transferable visual representations appear most valuable.

Fig.~\ref{fig:pretraining_convergence} illustrates the impact of encoder pretraining on the convergence behavior. As shown in Fig.~\ref{fig:pretraining_convergence}.a, all three models exhibit a rapid decrease in validation loss during the first few epochs with better convergence when using pretrained weights (ImageNet or DINO-v3). More precisely, DINOv3 pretraining achieves the lowest validation loss throughout training, reaching approximately 0.35 within the first 20--30 epochs and stabilizing around 0.41 by the end of training, while ImageNet pretraining follows a similar trend with a slightly higher final loss of approximately 0.43. In contrast, the scratch model converges much more slowly and quickly reaches a plateau around 0.56, remaining considerably higher than both pretrained counterparts throughout the entire training process.

\begin{table}[t]
\centering
\caption{Effect of encoder pretraining strategy on car damage segmentation. Three initialization schemes are compared: random initialization (training from scratch), ImageNet supervised pretraining, and DINOv3 self-supervised pretraining. Performance is reported using mean Dice (\%), mean IoU (\%), and mean HD95 (pixels).}
\label{tab:pretraining}
\begin{tabular}{lcccc}
\toprule
\textbf{Initialization} &  \textbf{Mean Dice} & \textbf{Mean IoU} & \textbf{Mean HD95} \\
\midrule
Scratch (random init.)      &  $49.63\pm0.58$ & $40.48\pm0.52$ & $44.95\pm2.12$ \\
ImageNet pretrained          &   $73.98\pm0.61$ & $64.87\pm0.62$ & $22.03\pm0.96$ \\
DINOv3 pretrained (w/o TTA) & $76.27\pm0.29$ & $67.55\pm0.29$ & $19.66\pm0.54$ \\
\bottomrule
\end{tabular}%
\end{table}
\begin{table}[t]
\centering
\caption{Class-wise Dice scores (\%) under different encoder pretraining strategies.}
\label{tab:pretraining_class}
\begin{tabular}{lccc}
\toprule
\textbf{Class}  & \textbf{Scratch}& \textbf{ImageNet} & \textbf{DINOv3 w/o TTA}  \\
\midrule
background     & 91.18 & 94.65 & \textbf{96.43}  \\
dent           & 48.08 & 64.90 & \textbf{77.24}  \\
scratch         & 38.32& 60.49 & \textbf{71.66} \\
crack           & 5.72& 29.24  & \textbf{42.13}  \\
glass\_shatter  & 65.31& 84.86 & \textbf{96.00} \\
lamp\_broken   & 47.05 & 60.87 & \textbf{76.58}  \\
tire\_flat      & 55.88& 77.40 & \textbf{80.81}  \\
\bottomrule
\end{tabular}%
\end{table}
The corresponding validation Dice curves in Fig.~\ref{fig:pretraining_convergence}.b further highlight the advantage of encoder pretraining. Both pretrained models exhibit a steep increase during the initial epochs, achieving Dice scores above 0.60 within approximately 15--20 epochs, whereas the scratch model improves much more gradually. DINOv3 consistently delivers the highest Dice score, stabilizing around 0.73--0.74 after approximately 80--100 epochs, while ImageNet pretraining converges to a slightly lower plateau of approximately 0.69--0.70. By comparison, the scratch model saturates at only 0.44--0.45 despite the same training duration. Although a slight increase in validation loss is observed for the pretrained models after convergence, their Dice scores remain stable or continue to improve marginally, indicating that this loss drift does not negatively affect segmentation quality. Overall, these results demonstrate that encoder pretraining substantially accelerates convergence and improves the segmentation performance, with DINOv3 providing the fastest convergence, the lowest validation loss, and the highest segmentation performance among the three initialization strategies.

\subsubsection{Impact of Test-Time Augmentation}
As shown in Table~\ref{tab:ablation_full}, test-time augmentation (TTA) consistently improves the overall segmentation performance across the evaluated ablation configurations, from the ConvNeXt-UNet baseline to the proposed ED-SegDINO model. The gains are particularly evident for the DINO-based models, where TTA increases the Dice score from 77.46\% to 78.06\% and the mean IoU from 69.01\% to 69.76\%, while reducing the HD95 from 18.42 to 18.26 pixels. These improvements indicate that aggregating predictions from multiple augmented views can provide more robust segmentation estimates at inference time. This is particularly relevant to car damage segmentation, where damage appearance can vary substantially in terms of scale, orientation, location, and visual characteristics.

Furthermore, Table~\ref{tab:ablation_class} provides a class-level comparison of the effect of TTA. The proposed ED-SegDINO model achieves strong performance across the challenging damage categories, with notable improvements for \textit{dent}, \textit{scratch}, \textit{crack}, and \textit{tire\_flat}, which exhibit substantial appearance variability and class imbalance. Among these categories, \textit{crack} remains the most challenging class across the evaluated architectures, likely due to its thin and elongated structures and relatively limited number of training samples. Nevertheless, ED-SegDINO with TTA achieves the highest Dice score for this class at 45.09\%, demonstrating the benefit of multi-view inference for delineating fine-grained damage structures.

An exception is observed for the \textit{glass\_shatter} class, for which the model without TTA achieves a higher Dice score than the TTA variant (96.00\% vs.~94.11\%). This indicates that the effect of TTA can vary across individual damage categories, particularly for classes that already achieve high segmentation accuracy. Nevertheless, this isolated decrease does not offset the overall improvement observed with TTA in the aggregate segmentation metrics.

\subsubsection{Visual Ablation Comparisons}
\begin{figure}[H]
\centering
\includegraphics[width=\textwidth]{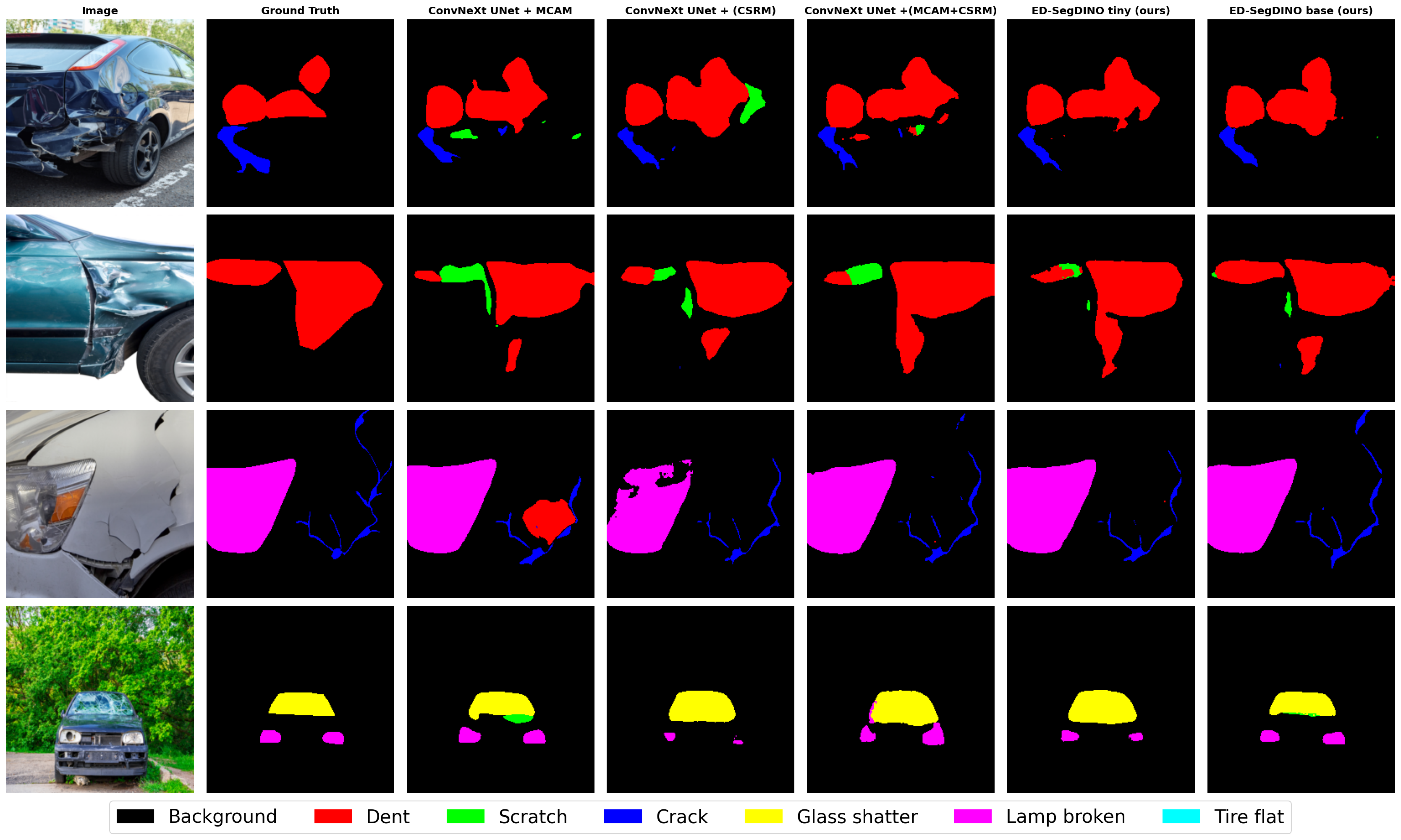}
\caption{Visual Qualitative Comparison of segmentation predictions masks across ablation studies.}
\label{fig:qualitative_comparison}
\end{figure}

Fig.~\ref{fig:qualitative_comparison} presents four qualitative examples illustrating the contribution of each component of the proposed ED-SegDINO architecture. These examples show how progressively incorporating the proposed components improves the quality of the predicted masks by reducing false-positive and false-negative regions and producing more accurate damage boundaries.

In the first example, both ConvNeXt-UNet + MCAM and ConvNeXt-UNet + CSRM produce false-positive regions, particularly where \textit{scratch} is attached to \textit{dent} and \textit{crack} damage. A similar behavior is observed in the second example, where the \textit{scratch} region is incorrectly extended behind the \textit{crack} region. These errors are substantially reduced when MCAM and CSRM are combined in ConvNeXt-UNet + MCAM + CSRM. In the first example, the erroneous \textit{crack} region is further eliminated in both the ED-SegDINO-Tiny and ED-SegDINO-Base configurations, indicating improved discrimination between closely located damage categories.

The third example further highlights the complementary effects of the proposed components. In the ConvNeXt-UNet + MCAM configuration, a false-positive \textit{dent} region is incorrectly attached to the \textit{crack} damage, whereas ConvNeXt-UNet + CSRM produces a false-negative region for \textit{lamp\_broken}. When MCAM and CSRM are combined, both the false-positive \textit{crack} region and the missed \textit{lamp\_broken} region are substantially corrected. The complete ED-SegDINO architecture further improves the delineation of the damage boundaries.

In the final example, ConvNeXt-UNet + MCAM produces a false-positive \textit{scratch} region adjacent to the \textit{glass\_shatter} damage, while ConvNeXt-UNet + CSRM misses a substantial portion of the \textit{lamp\_broken} region. These errors are progressively reduced when the proposed components are combined, with the complete ED-SegDINO architecture producing more coherent and better-localized damage masks. Overall, the qualitative comparisons demonstrate that MCAM and CSRM provide complementary benefits: their combination helps suppress false-positive and false-negative predictions, while the complete ED-SegDINO architecture further improves the spatial delineation of individual damage regions and their boundaries.

\subsection{Comparison with State-of-the-Art Methods}
\label{sec}

To evaluate the effectiveness of the proposed approach, we compare \textit{ED-SegDINO} with a diverse set of state-of-the-art (SOTA) segmentation architectures, including convolutional baselines (U-Net~\cite{ronneberger2015}, Att-UNet~\cite{oktay2018attention}), transformer-based models (TransUNet~\cite{chen2021transunet}, Swin-UNet~\cite{cao2022swinunet}, SegFormer~\cite{xie2021segformer}), DINO-pretrained encoders combined with a standard U-Net decoder (DINOv2~\cite{oquab2023dinov2} + U-Net Decoder and DINOv3~\cite{simeoni2025dinov3} + U-Net Decoder), and an adaptation of EffED-Unet~\cite{moon2026} to multi-class semantic segmentation. We also include DCN+~\cite{cardd2023}, which was originally introduced with the CarDD dataset for instance segmentation. The CNN, transformer, DINO-based, and EffED-Unet models are trained using the same experimental settings as our approach, as described in Section~\ref{expset}. For DCN+, we follow the training settings reported in~\cite{cardd2023} and convert the predicted instance-level masks and their corresponding class labels into semantic segmentation masks for evaluation.

For comparison with the SOTA approaches, we use Dice, IoU, and HD95 as the primary segmentation metrics. Table~\ref{tab:sota} summarizes the overall segmentation performance together with model complexity in terms of the number of parameters and FLOPs, while Table~\ref{tab:sota_class} provides a detailed comparison of class-wise Dice scores. Fig.~\ref{fig:sota_qualitative} further illustrates the qualitative differences between ED-SegDINO and representative SOTA architectures.

\subsubsection{Global Performance}
\label{sec}

Table~\ref{tab:sota} shows clear differences in segmentation performance across the evaluated architectural families. The conventional CNN-based models provide relatively weak baselines, particularly in terms of boundary accuracy, with U-Net and Att-UNet achieving mean Dice scores of 61.03\% and 61.63\% and mean HD95 values of 31.57 px and 31.34 px, respectively. These results indicate the difficulty of accurately representing the irregular and fine-grained structures characteristic of car damage when using conventional encoder--decoder architectures trained from scratch.

Transformer-based architectures generally improve the overlap-based metrics and, for some models, substantially improve boundary accuracy. Swin-UNet achieves a mean Dice of 73.82\%, a mean IoU of 64.52\%, and a mean HD95 of 22.13 px, outperforming TransUNet in all three metrics. SegFormer provides a substantially smaller computational footprint, with only 3.72M parameters and 1.34G FLOPs, while achieving a mean Dice of 71.49\%. However, its mean HD95 of 56.53 px indicates considerably less accurate boundary delineation. These results suggest that computational efficiency and segmentation quality are not necessarily correlated, and that the architecture used to represent and decode spatial damage patterns plays an important role in this task.

The adaptation of EffED-Unet~\cite{moon2026} improves upon the conventional CNN baselines, achieving a mean Dice of 66.16\% and a mean HD95 of 29.81 px. However, its performance remains below that of the stronger transformer-based architectures. The comparison with DCN+ provides a different perspective. Although DCN+ was specifically developed for the CarDD dataset, its instance-segmentation formulation does not translate directly into equally effective semantic segmentation. After converting its instance-level predictions into class-wise semantic masks, DCN+ achieves a mean Dice of 66.21\%, while its mean HD95 reaches 54.21 px. In particular, its boundary accuracy is substantially lower than that of U-Net, which achieves an HD95 of 31.57 px. Moreover, DCN+ requires a considerably larger computational budget, with 64.05M parameters and 268.11G FLOPs. These results suggest that optimizing for instance-level mask separation does not necessarily provide the spatial consistency required for dense semantic prediction.

A more substantial improvement is obtained when DINO-pretrained encoders are introduced. DINOv2 combined with the standard U-Net decoder achieves a mean Dice of 75.26\%, a mean IoU of 66.49\%, and a mean HD95 of 19.96 px, improving upon both the conventional CNN and transformer baselines in terms of overlap and boundary accuracy. DINOv3, using the same decoder, achieves a mean Dice of 72.46\%, a mean IoU of 63.49\%, and a mean HD95 of 21.37 px. Although DINOv3 provides substantially better boundary accuracy than the CNN baselines and SegFormer, its overlap performance remains below that of Swin-UNet and DINOv2. The difference between the two DINO encoders when coupled with an identical decoder further indicates that stronger pretraining alone does not necessarily guarantee better downstream segmentation performance. This observation is consistent with the ablation study in Section~\ref{sec} and motivates the use of a decoder specifically designed to exploit the characteristics of the pretrained features.

ED-SegDINO further improves upon the DINO-based configurations while maintaining a moderate computational cost. The ED-SegDINO-tiny model achieves a mean Dice of 76.27\%, a mean IoU of 67.55\%, and a mean HD95 of 19.66 px using only 7.41G FLOPs. With TTA, these metrics improve to 77.38\%, 68.72\%, and 18.95 px, respectively. Increasing the model capacity to the base configuration further improves the segmentation performance, with ED-SegDINO-base achieving a mean Dice of 77.46\%, mean IoU of 69.01\%, and mean HD95 of 18.42 px. Applying TTA further improves the results to 78.06\%, 69.76\%, and 18.26 px, respectively, corresponding to the strongest overall performance among the evaluated configurations.

Taken together, the results indicate that the advantage of ED-SegDINO does not simply arise from increasing model capacity or computational cost. The consistent improvement over both conventional semantic segmentation architectures and DINO-based models using a standard U-Net decoder suggests that the proposed encoder--decoder design is effective at combining pretrained visual representations with the spatial precision required for car damage segmentation. The results also show that these improvements can be achieved with the tiny configuration at a substantially lower computational cost than several competing architectures.

\subsubsection{Per-Class Performance}

Table~\ref{tab:sota_class} provides a class-wise comparison of Dice scores and highlights differences in the segmentation of individual damage categories. ED-SegDINO without TTA achieves the highest Dice scores for \textit{background}, \textit{dent}, \textit{scratch}, and \textit{crack}, reaching 96.60\%, 78.31\%, 72.52\%, and 43.78\%, respectively. The improvement is particularly notable for the \textit{crack} class, where ED-SegDINO achieves 43.78\%, compared with 39.13\% for DINOv2, 39.50\% for DCN+, and 38.01\% for TransUNet. This result suggests that the proposed architecture is particularly effective for thin and irregular damage structures.

For \textit{dent} and \textit{scratch}, ED-SegDINO with TTA improves upon the DINOv2-based model by 1.18 and 0.97 percentage points, respectively. The improvement is also observed for the \textit{background} class, where ED-SegDINO reaches 96.60\%, compared with 96.32\% for DINOv2.

Two classes show different behavior. For \textit{lamp\_broken}, Swin-UNet achieves the highest Dice score of 79.12\%, slightly above the ED-SegDINO score of 78.90\%. For \textit{tire\_flat}, ED-SegDINO with TTA obtains the highest score at 84.45\%, compared with 83.29\% for TransUNet and 82.63\% for DCN. For \textit{glass\_shatter}, ED-SegDINO without TTA achieves 96.00\%, slightly higher than the 95.33\% obtained with TTA. This difference indicates that the benefit of TTA is not uniform across individual damage categories, even though it improves the overall segmentation metrics.

The instance-segmentation-derived DCN+ model obtains a relatively competitive result for \textit{glass\_shatter}, with a Dice score of 88.79\%. However, its performance is considerably lower for \textit{lamp\_broken}, where it achieves 60.20\%. These class-wise differences further illustrate the challenges of treating car-damage segmentation as an instance-segmentation problem rather than as a semantic-segmentation task based on an encoder-decoder architecture. Overall, the class-wise results demonstrate that ED-SegDINO provides strong performance across both large damage regions and more challenging fine-grained structures, while the remaining differences across classes highlight complementary characteristics among the competing architectures.

\subsubsection{Visual Comparisons with the State-of-the-Art}

\begin{figure}[H]
\centering
\includegraphics[width=\textwidth]{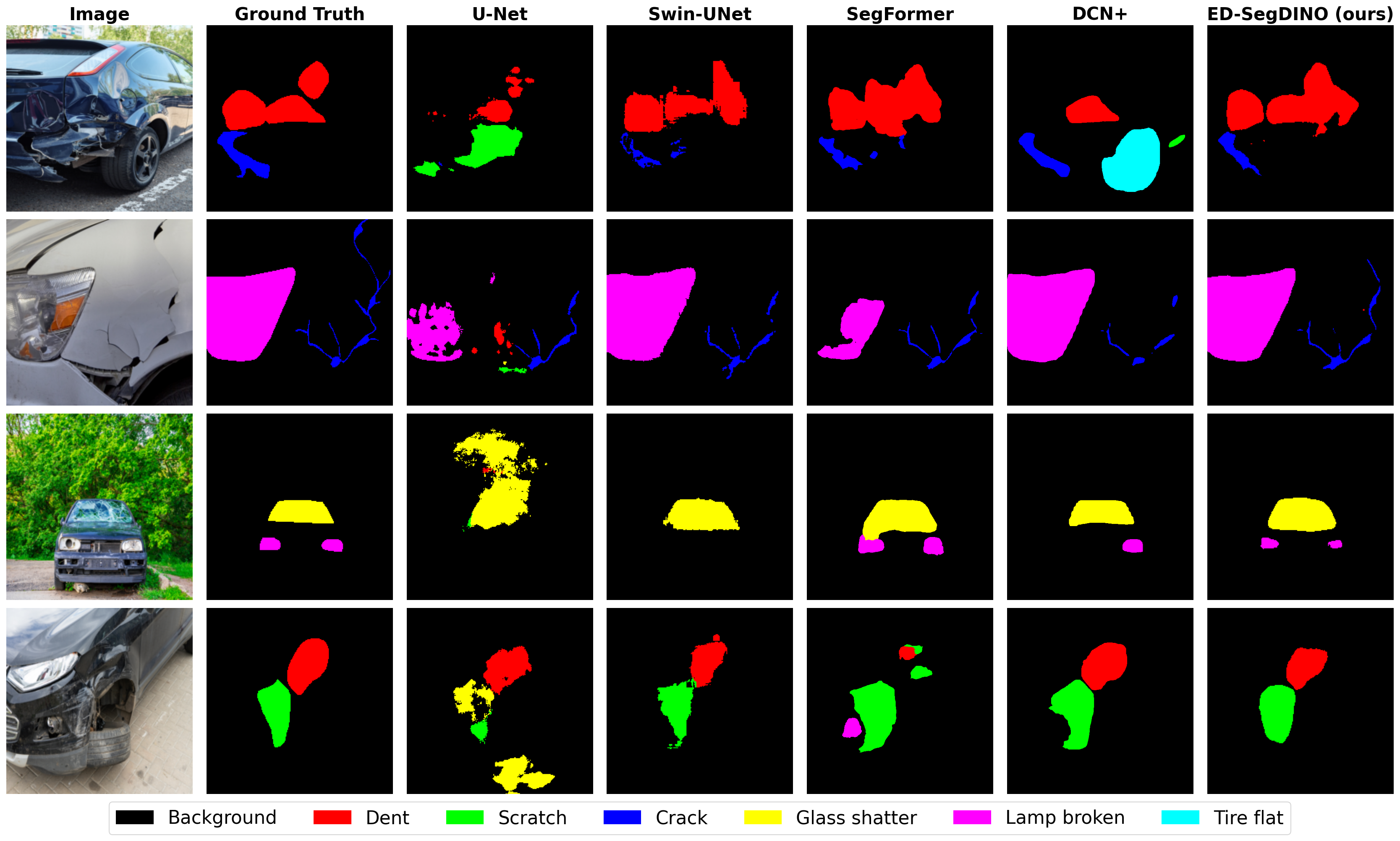}
\caption{Qualitative comparison of predicted car damage segmentation masks between ED-SegDINO and representative state-of-the-art architectures.}
\label{fig:sota_qualitative}
\end{figure}

Fig.~\ref{fig:sota_qualitative} provides qualitative comparisons between ED-SegDINO and representative SOTA architectures, including U-Net, Swin-UNet, SegFormer, and DCN+, on four car damage examples. Across the examples, the comparison methods exhibit noisier predicted masks, particularly U-Net. This observation may be related to the absence of pretrained encoder weights in U-Net. The figure also shows false-positive regions in some predictions, such as scratch and tire-flat regions for DCN+ in the first example and a lamp-broken region for SegFormer in the fourth example. Conversely, some comparison methods partially or completely miss damaged regions, such as the lamp-broken region in the fourth example for Swin-UNet and DCN+.

Regarding boundary precision, the comparison methods show less accurate delineation for both small and large damage regions in the illustrated examples. In contrast, ED-SegDINO produces more complete and spatially consistent masks, particularly for thin and elongated structures such as cracks, while also maintaining accurate segmentation of larger and more homogeneous damage regions such as glass shatter. These qualitative observations are consistent with the quantitative improvements in Dice, IoU, and HD95 reported in Table~\ref{tab:sota}.

\begin{table}[tp]
\centering
\caption{Comparison of state-of-the-art methods for car damage segmentation on the CarDD dataset. Segmentation performance is reported using mean Dice, mean IoU, and mean HD95, while computational complexity is reported in terms of the number of parameters (M) and FLOPs (G). For DCN+~\cite{cardd2023}, the reported results are obtained from the released instance segmentation model, with the instance-level masks and corresponding class labels converted into semantic segmentation masks for evaluation.}
\label{tab:sota}
\resizebox{\textwidth}{!}{%
\begin{tabular}{lccccc}
\toprule
\textbf{Model} &
\textbf{Mean Dice (\%)} &
\textbf{Mean IoU (\%)} &
\textbf{Mean HD95 (px)} &
\textbf{Params (M)} &
\textbf{FLOPs (G)} \\
\midrule

U-Net~\cite{ronneberger2015}
& $61.03\pm1.27$ & $51.63\pm1.09$ & $31.57\pm1.41$ & 7.85 & 10.76 \\

\midrule
Att-UNet~\cite{oktay2018attention}
& $61.63\pm0.62$ & $52.26\pm0.56$ & $31.34\pm1.39$ & 7.98 & 11.08 \\

\midrule
TransUNet~\cite{chen2021transunet}
& $72.92\pm0.79$ & $63.55\pm0.72$ & $34.98\pm0.31$ & 105.28 & 25.40 \\

\midrule
Swin-UNet~\cite{cao2022swinunet}
& $73.82\pm0.72$ & $64.52\pm0.11$ & $22.13\pm0.01$ & 41.38 & 8.73 \\

\midrule
SegFormer~\cite{xie2021segformer}
& $71.49\pm0.68$ & $61.74\pm0.72$ & $56.53\pm1.24$ & 3.72 & 1.34 \\

\midrule
EffED-Unet~\cite{moon2026}
& $66.16\pm1.08$ & $56.64\pm0.84$ & $29.81\pm1.46$ & 22.39 & 8.42 \\

\midrule
DCN+~\cite{cardd2023}
& $66.21\pm0.39$ & $60.68\pm0.37$ & $54.21\pm1.64$ & 64.05 & 268.11 \\

\midrule
DINOv2~\cite{oquab2023dinov2} + U-Net Decoder
& $75.26\pm0.95$ & $66.49\pm0.88$ & $19.96\pm0.85$ & 25.66 & 18.89 \\

\midrule
DINOv3~\cite{simeoni2025dinov3} + U-Net Decoder
& $72.46\pm1.08$ & $63.49\pm1.04$ & $21.37\pm0.89$ & 25.27 & 13.33 \\

\midrule\midrule

\textbf{ED-SegDINO-tiny (ours)}
& $76.27\pm0.29$ & $67.55\pm0.29$ & $19.66\pm0.54$ & 45.10 & 7.41 \\

\textbf{ED-SegDINO-tiny + TTA (ours)}
& $\mathbf{77.38\pm0.71}$ & $\mathbf{68.72\pm0.67}$ & $\mathbf{18.95\pm0.55}$ & 45.10 & 7.41 \\

\midrule\midrule

\textbf{ED-SegDINO-base (ours)}
& $77.46\pm1.32$ & $69.01\pm1.48$ & $18.42\pm1.00$ & 110.25 & 19.51 \\

\textbf{ED-SegDINO-base + TTA (ours)}
& $\mathbf{78.06\pm1.61}$ & $\mathbf{69.76\pm1.68}$ & $\mathbf{18.26\pm0.79}$ & 110.25 & 19.51 \\

\bottomrule
\end{tabular}%
}
\end{table}


\begin{table}
\centering
\caption{Per-class Dice score comparison with state-of-the-art methods (\%).}
\label{tab:sota_class}
\renewcommand{\arraystretch}{1.3}
\setlength{\tabcolsep}{3pt}
\scriptsize
\resizebox{\textwidth}{!}{%
\begin{tabular}{lccccccccccc}
\toprule
\textbf{Class}
  & \textbf{U-Net}
  & \textbf{Att-UNet}
  & \textbf{TransUNet}
  & \textbf{Swin-UNet}
  & \textbf{SegFormer}
  & \textbf{EffED-Unet}
  & \textbf{DCN+}
  & \textbf{DINOv2}
  & \textbf{DINOv3}
  & \textbf{ED-SegDINO w/o}
  & \textbf{ED-SegDINO w/} \\
\midrule

background
  & 94.05 & 94.21 & 95.67 & 95.83 & 95.46 & 94.65
  &  94.93 & 96.32 & 95.93 & 96.43 & \textbf{96.60} \\

dent
  & 63.02 & 62.60 & 72.71 & 74.44 & 71.96 & 64.90
  & 67.16 & 77.13 & 76.00 & 77.24 & \textbf{78.31} \\

scratch
  & 56.70 & 57.41 & 65.63 & 68.41 & 67.83 & 60.49
  &  63.58 & 71.55 & 69.05 & 71.66 & \textbf{72.52} \\

crack
  & 27.72 & 27.87 & 38.01 & 37.74 & 36.45 & 29.24
 & 39.50 & 39.13 & 33.32 & 42.13 & \textbf{43.78} \\

glass\_shatter
  & 71.85 & 72.77 & 91.13 & 89.94 & 88.03 & 84.86
  &  88.79 & 95.27 & 89.85 & \textbf{96.00} & 95.33 \\

lamp\_broken
  & 58.34 & 60.18 & 73.87 & \textbf{79.12} & 73.03 & 60.87
   & 60.20 & 75.62 & 73.24 & 76.58 & 78.90 \\

tire\_flat
  & 55.14 & 56.35 & 83.29 & 75.89 & 73.66 & 77.40
  &  78.01 & 78.49 & 76.71 & 80.81 & \textbf{84.45} \\

\bottomrule
\end{tabular}%
}
\end{table}

\section{Limitations and Future Work}
\label{sec:limitations}

Despite the strong performance achieved by ED-SegDINO, several limitations remain.

\textbf{Fine-grained damage categories.} As shown in Tables~\ref{tab:ablation_class} and~\ref{tab:sota_class}, the \textit{crack} class consistently obtains the lowest Dice score across all architectures, including ours (43.78\%). This is explained by the thin, elongated, and low-contrast nature of cracks, combined with their limited representation in the training set. Future work could address this through class-specific loss re-weighting, boundary-aware losses (e.g., topology-preserving or distance-transform-based losses), or targeted data augmentation for thin structures.

\textbf{Class imbalance and dataset scale.} Rare damage types such as \textit{glass\_shatter} exhibit high inter-run variance (Table~\ref{tab:ablation_class}), suggesting that the limited number of annotated samples for underrepresented categories affects the stability of the learned representations. Scaling the training data, either through additional real-world annotations or synthetic augmentation (e.g., diffusion-based damage synthesis), could improve robustness for these classes.

\textbf{Computational cost.} While ED-SegDINO offers a favorable accuracy--efficiency trade-off compared to heavier Transformer-based baselines such as TransUNet (Table~\ref{tab:sota}), the base variant remains substantially more expensive (19.51 GMACs, 110.25M parameters) than the tiny variant or purely convolutional baselines. Deployment on resource-constrained edge devices (e.g., on-site mobile inspection) would benefit from further model compression, such as knowledge distillation from the base to the tiny variant, quantization, or pruning of the frozen DINOv3 backbone.

\section{Conclusion}
\label{sec:conclusion}

In this work, we investigated the effectiveness of DINO-pretrained foundation models as encoders for car surface damage segmentation and proposed ED-SegDINO, an encoder–decoder architecture that combines a DINOv3-pretrained ConvNeXt encoder with a dedicated decoder for vehicle damage segmentation. The decoder incorporates three complementary components: a Cross-Scale Skip Refinement Module (CSRM) for progressively refining features from the first three encoder levels, a Multi-Scale Context Aggregation Module (MCAM) for enhancing bottleneck representations, and deformable convolution-based reconstruction layers for recovering fine-grained spatial details.

The ablation studies demonstrate that DINOv3 self-supervised pretraining provides an effective initialization for car damage segmentation, consistently improving performance over both training from scratch and conventional ImageNet-supervised pretraining. The improvements are particularly evident for challenging fine-grained damage structures, such as cracks and dents. The ablation results further indicate that MCAM, CSRM, and deformable convolutions each contribute to improved segmentation quality and boundary delineation. Test-time augmentation provides an additional improvement in overall performance, although its effect varies across individual damage categories.

On the public CarDD benchmark, ED-SegDINO achieves competitive performance across the evaluated segmentation metrics and outperforms several existing CNN-, Transformer-, and DINO-based segmentation architectures, as well as state-of-the-art architectures specifically developed for car-damage segmentation, across multiple evaluation measures and damage categories. The class-wise results indicate that the proposed architecture is effective for both large damage regions and fine-grained structures, including cracks and scratches. In addition to segmentation accuracy, ED-SegDINO maintains a substantially lower parameter and computational footprint than the heaviest Transformer-based models, offering a favorable balance between segmentation performance and computational efficiency. The observed training dynamics, including faster convergence and a relatively small training–validation gap, further suggest stable optimization and generalization on the evaluated benchmark.

Despite these results, fine-grained and highly irregular damage categories remain challenging, highlighting opportunities for further improvement. Future work will focus on more effective modeling of fine-scale damage structures, extending the framework toward joint damage segmentation and severity estimation, and evaluating robustness under real-world and out-of-distribution acquisition conditions.

\section{Acknowledgments}

The project (23IND08 DI-Vision) has received funding from the European Partnership on Metrology, co-financed from the European Union’s Horizon Europe Research and Innovation Programme and by the Participating States.

\end{document}